\documentclass{article}

\usepackage{PRIMEarxiv}

\usepackage[utf8]{inputenc} 
\usepackage[T1]{fontenc}    
\usepackage{hyperref}       
\usepackage{url}            
\usepackage{booktabs}       
\usepackage{amsfonts}       
\usepackage{nicefrac}       
\usepackage{microtype}      
\usepackage{lipsum}
\usepackage{fancyhdr}       
\usepackage{graphicx}       
\usepackage{natbib}
\usepackage{amsmath, amssymb}
\usepackage{booktabs, placeins}
\usepackage{caption}
\usepackage{subcaption}
\usepackage[most]{tcolorbox}
\newtcblisting{modeloutput}[1]{
  breakable, listing only, title={#1},
  colback=gray!4, colframe=gray!55, fonttitle=\bfseries\small,
  listing options={basicstyle=\ttfamily\scriptsize, breaklines=true,
                   columns=fullflexible, keepspaces=true}
}
\setcitestyle{round}
\hypersetup{colorlinks=true, citecolor=blue, linkcolor=blue, urlcolor=blue}
\graphicspath{{media/}}     

\title{BB-GRPO: An Uncentered Brevity Bonus for Chain-of-Thought Compression
}

\author{
  Anar Lavrenov \\
  \texttt{anarstanislavlavrenov@gmail.com} \\
}

\begin{document}
\maketitle

\begin{abstract}
Reasoning models spend many tokens on chain-of-thought, which raises inference cost. Several length-aware variants of GRPO center the length signal, so long but correct traces receive a negative advantage. We observe that under strong compression such a rule loses accuracy: with the literal L-GRPO formula, MATH-500 accuracy falls from 90.2\% to 70.8\% between 150 and 200 episodes. We propose BB-GRPO, which adds a non-negative, non-centered brevity bonus to the advantage of correct traces including in groups that also contain incorrect ones, proportional to how much shorter a trace is than the longest correct trace in its group; a single coefficient weights the bonus. The bonus and the policy loss are computed on reasoning tokens only, which reduces the number of tokens in each update. With Qwen3.5-4B and LoRA under an 8,192-token budget, BB-GRPO increases MATH-500 accuracy from 50.0\% to 91.6--93.2\% and cuts the median reasoning length from 7,475 to 508--534 tokens in two runs, without degradation over the same training budget. In the same protocol, it is 2.7$\times$ shorter and 2.6--4.2 points more accurate than the DDCA rule, and matches or exceeds the best checkpoints of L-GRPO and of the SCA think rule, both of which lose accuracy by the end of the same training budget.
\end{abstract}

\section{Introduction}
Reasoning models reach correct answers at a high token cost. On MATH-500, the base
model in our experiments spends a median of 7{,}475 reasoning tokens per problem, and
on the two hardest difficulty levels more than half of its traces exhaust an
8{,}192-token budget. Our work starts from a simple observation: when several
solutions to the same problem are sampled, the correct ones differ widely in reasoning
length. Shorter correct trajectories therefore already exist in the policy and can be
reinforced.

Existing length-aware variants of GRPO \citep{shao2024deepseekmathpushinglimitsmathematical} differ in how the length signal enters the
update. Several apply it to the reward before group normalization
\citep{song2026walkrunconcisellm, yi2025shorterbetterguidingreasoningmodels, tian2026scasegmentwisecotcompression} or center it among correct traces
\citep{peng2026thinkdenselongdynamic}, so a long but correct trace can receive a negative advantage. We observe
that under strong compression pressure such a rule loses accuracy
(Section~\ref{sec:exp-rules}). Others normalize length by a fixed maximum
\citep{song2026walkrunconcisellm, li2026drpoefficientreasoningdecoupled}, which ties the signal to an absolute scale. Most compute the
policy loss over the whole completion; SCA \citep{tian2026scasegmentwisecotcompression} routes compression to reasoning
tokens but still trains answer tokens with a separate alignment objective. Some
methods also add components beyond the advantage, such as a different training
objective \citep{li2026drpoefficientreasoningdecoupled} or a frozen reference model \citep{tian2026scasegmentwisecotcompression}.

We present BB-GRPO, a one-line change to GRPO. After group normalization, each correct
trace receives an additive bonus proportional to how much shorter it is than the
longest correct trace in its group. The bonus is non-negative and is not centered, so
a long correct trace is never pushed below zero, and it depends on relative rather
than absolute length. A single coefficient $\lambda$ weights the bonus.
Both the bonus and the policy loss are computed on reasoning tokens only, which
shortens every update pass.

The form of the bonus is close to the length reward of LC-R1
\citep{cheng2025optimizinglengthcompressionlarge}, which also compares a correct response with the longest
correct one in its group; there the term is part of the reward and the group
mean is subtracted, so a long correct response can still receive a negative
advantage. Adding a non-negative, uncentered length bonus after the advantage
is computed was proposed for open-ended tasks with graded rewards in QGLAS
\citep{weng2026qualitydeterminesdirectionlength}. QGLAS gives the bonus only to responses whose quality
advantage is positive and that are shorter than their mean length, so in a
group where all rewards are equal it gives no length signal, whereas in
BB-GRPO such all-correct groups are exactly where the bonus acts alone.

With Qwen3.5-4B and LoRA under an 8{,}192-token budget, BB-GRPO raises MATH-500
accuracy from 50.0\% to 91.6--93.2\% and cuts median reasoning length from 7{,}475 to
508--534 tokens across two runs. In the same protocol, it is 2.7$\times$ shorter and 2.6--4.2 points more accurate than the DDCA rule, and matches or exceeds the best checkpoints of L-GRPO and of the SCA think rule, both of which lose accuracy by the end of the same training budget.

\section{BB-GRPO}
\label{sec:method}

In this section, we introduce BB-GRPO --- a modification of GRPO for reasoning
compression.

For a question $q$, the policy $\pi_\theta$ samples a group of $G$ responses
$o_1, \dots, o_G$. Each response $o_i$ receives a binary reward
$r_i \in \{0, 1\}$ for the correctness of its final answer. We denote by $L_i$ the number of reasoning tokens in $o_i$: all generated tokens
up to and including the closing \texttt{</think>} token; the tokens of the final
answer are not counted. A response that reaches the generation limit before closing its reasoning receives $r_i = 0$, and all of its generated tokens are counted as reasoning.

First, we calculate the maximum length based only on the correct responses:
\begin{equation}
L_{\max} = \max\limits_{i : r_i = 1} L_i .
\label{eq:lmax}
\end{equation}
Then we calculate the bonus as follows:
\begin{equation}
b_i = \left(1 - \frac{L_i}{L_{\max}}\right) \cdot r_i ,
\label{eq:bonus}
\end{equation}
and set $b_i = 0$ when no response in the group is correct.

After that, we add this bonus to the base GRPO advantage, which is defined for
groups with $\operatorname{std}(\{r_1, \dots, r_G\}) > 0$ as
\begin{equation}
A_i = \frac{r_i - \operatorname{mean}(\{r_1, \dots, r_G\})}
           {\operatorname{std}(\{r_1, \dots, r_G\})} ,
\label{eq:grpo-adv}
\end{equation}

where $\operatorname{std}$ is the unbiased sample standard deviation. The
BB-GRPO advantage is
\begin{equation}
A_i^{\text{BB}} = \begin{cases}
A_i + \lambda b_i, & \text{if } \operatorname{std}(\{r_1, \dots, r_G\}) > 0, \\
\lambda b_i, & \text{if } \operatorname{std}(\{r_1, \dots, r_G\}) = 0
               \text{ and } \sum\limits_{j=1}^G r_j > 0, \\
0, & \text{otherwise,}
\end{cases}
\label{eq:bb-adv}
\end{equation}
where $\lambda \ge 0$ weights the bonus.

The bonus satisfies $b_i \in [0, 1)$ and equals zero for incorrect responses and
for the longest correct one. It is added after group normalization and is not
centered. Therefore, in a group where all responses are correct, every advantage
is non-negative: shorter responses are reinforced, and the longest one receives
zero rather than a negative value. In such a group the GRPO advantage is zero,
so the bonus is the only training signal. When a group contains a single correct
response, $b_i = 0$ for all $i$ and Eq.~\ref{eq:bb-adv} coincides with GRPO.

Finally, we update the policy using the standard GRPO objective without KL penalty, but compute the
loss exclusively over the reasoning tokens $\mathcal{R}_i$ (excluding the final
answer tokens):
\begin{equation}
\mathcal{L}_{\text{BB-GRPO}}(\theta) = -\frac{1}{G} \sum_{i=1}^G
\frac{1}{|\mathcal{R}_i|} \sum_{t \in \mathcal{R}_i}
\log \pi_\theta(o_{i,t} \mid q, o_{i,<t}) \, A_i^{\text{BB}} ,
\label{eq:loss}
\end{equation}
where $\mathcal{R}_i$ is the set of these reasoning token positions, so that
$|\mathcal{R}_i| = L_i$. Since we take a single gradient step per group of rollouts,
$\pi_\theta = \pi_{\theta_{\text{old}}}$ at update time, and the gradient of the
clipped PPO \citep{schulman2017proximalpolicyoptimizationalgorithms}  surrogate of GRPO coincides with the gradient of Eq.~\ref{eq:loss}.

Because the bonus is given only to correct responses, its share of the update
depends on the accuracy of the policy. In a group that contains incorrect
responses, every correct response, including the longest one, receives the
positive GRPO advantage, and the bonus only changes the relative weight among
them. In a group where all responses are correct, the GRPO advantage is zero and
the update consists of the bonus alone. The pressure on length therefore grows
with the fraction of all-correct groups: it is weak while the model is still
learning to solve the task and becomes dominant once most groups are solved. This motivates early stopping on validation accuracy (Appendix~\ref{app:stopping}).

\section{Experiments}
\label{sec:experiments}

\subsection{Setup}

We conducted all experiments with the Qwen3.5-4B model. Training questions are
taken from the training split of the MATH dataset \citep{hendrycks2021measuringmathematicalproblemsolving}, and evaluation uses MATH-500.
For the comparison with vanilla GRPO, we did not filter by difficulty level and
focused exclusively on the algebra domain. For the comparison with other
algorithms, we included only difficulty levels 4--5 across all subjects. Each
training episode uses one question, and a run lasts 200 or 400 episodes. The
validation set used during training comprises 96 MATH-500 questions drawn from
the same domain and difficulty levels as the training questions. Additionally, we
evaluated the checkpoints of the second comparison on the full MATH-500 set.

We apply LoRA \citep{hu2021loralowrankadaptationlarge} with rank 16 and $\alpha = 32$ and use the AdamW \citep{loshchilov2019decoupledweightdecayregularization} optimizer with a
learning rate of $2 \times 10^{-5}$ and gradient clipping at 1.0. For every
question the policy samples $G = 8$ responses at temperature 1.0 without top-$k$
or top-$p$ truncation. Evaluation draws one sample per question at temperature
1.0 with top-$p = 0.95$ and top-$k = 20$. All runs use the same seed; since
generation on GPU is not deterministic, repeated runs differ and we report them
as separate runs.

\subsection{Comparison with Vanilla GRPO}

\begin{figure}[!htbp]
  \centering
  \includegraphics[width=0.85\linewidth]{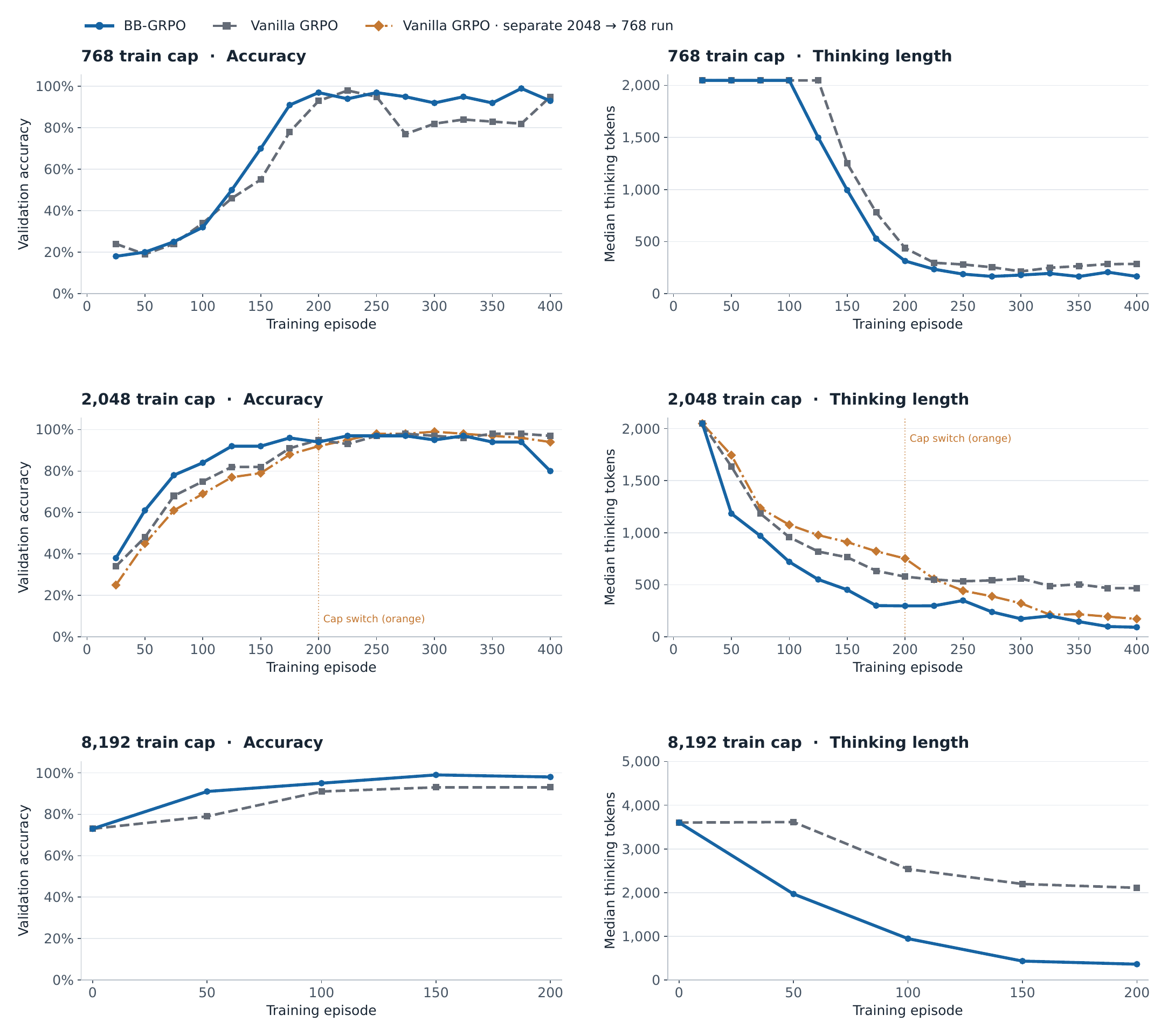}
  \caption{BB-GRPO ($\lambda = 0.25$) and vanilla GRPO on the MATH-500 algebra
  subset ($n = 96$) under three training generation caps. Evaluation uses a
  2{,}048-token budget for the 768 and 2{,}048 rows and an 8{,}192-token budget
  for the 8{,}192 row.}
  \label{fig:algebra-curves}
\end{figure}

The comparison with vanilla GRPO was conducted across three training generation
caps: 768, 2{,}048, and 8{,}192 tokens, with $\lambda = 0.25$ for BB-GRPO.
Figure~\ref{fig:algebra-curves} shows the learning curves, and
Table~\ref{tab:algebra-caps} compares the two methods at episode 200, the
training budget shared by all runs. In our runs, the gap in compression between BB-GRPO and vanilla GRPO widens as the training cap increases: BB-GRPO is 1.40$\times$ shorter at a cap of 768 tokens, 1.95$\times$ at 2{,}048, and 5.81$\times$ at 8{,}192, at comparable
accuracy.

Since a lower cap is itself a way to shorten reasoning, we also trained vanilla
GRPO with a cap schedule: 2{,}048 tokens for the first 200 episodes and 768
tokens for episodes 200--400 (orange curve in Figure~\ref{fig:algebra-curves}). With this schedule vanilla GRPO reaches 94\% accuracy at 172 tokens at episode
400. BB-GRPO at a constant 2{,}048-token cap passes the same point 100 episodes
earlier (95\% at 173 tokens at episode 300) and reaches 99 tokens at 94\% by episode 375 (Figure~\ref{fig:algebra-curves}).

\begin{table}[!htbp]
\centering
\begin{tabular}{lccccc}
\toprule
 & \multicolumn{2}{c}{Accuracy (\%)} & \multicolumn{2}{c}{Tokens} & \\
\cmidrule(lr){2-3} \cmidrule(lr){4-5}
Train cap & Vanilla & BB-GRPO & Vanilla & BB-GRPO & Compression \\
\midrule
768     & 93 & 97 & 437     & 313 & 1.40$\times$ \\
2{,}048 & 95 & 94 & 578     & 297 & 1.95$\times$ \\
8{,}192 & 93 & 98 & 2{,}110 & 363 & 5.81$\times$ \\
\bottomrule
\end{tabular}
\caption{Vanilla GRPO and BB-GRPO ($\lambda = 0.25$) on the MATH-500 algebra
subset ($n = 96$) at training episode 200, for the runs shown in
Figure~\ref{fig:algebra-curves}. Tokens: median reasoning length.}
\label{tab:algebra-caps}
\end{table}

\FloatBarrier

\subsection{Comparison with Length-Aware Advantage Rules}
\label{sec:exp-rules}

We compare BB-GRPO with three published advantage rules: L-GRPO
\citep{song2026walkrunconcisellm}, DDCA \citep{peng2026thinkdenselongdynamic},
and the think rule of SCA \citep{tian2026scasegmentwisecotcompression}. To
isolate the rule itself, we implemented each of them in our protocol: only the
advantage function is replaced, while the model, LoRA configuration, data, and
the restriction of length and loss to reasoning tokens stay the same.
Hyperparameters follow the original papers. For L-GRPO we run both
$\varepsilon = 10^{-6}$, the default of the verl framework, and
$\varepsilon = 0$, the formula as written in the paper. For DDCA we use
$\beta = 0.3$. For SCA we use the reward and difficulty weighting for reasoning
tokens with $\alpha = 0.5$, without the answer-alignment objective of the full
method. All runs use an 8{,}192-token cap and 200 episodes on level 4--5
questions.

\begin{figure}[!htbp]
  \centering
  \includegraphics[width=\linewidth]{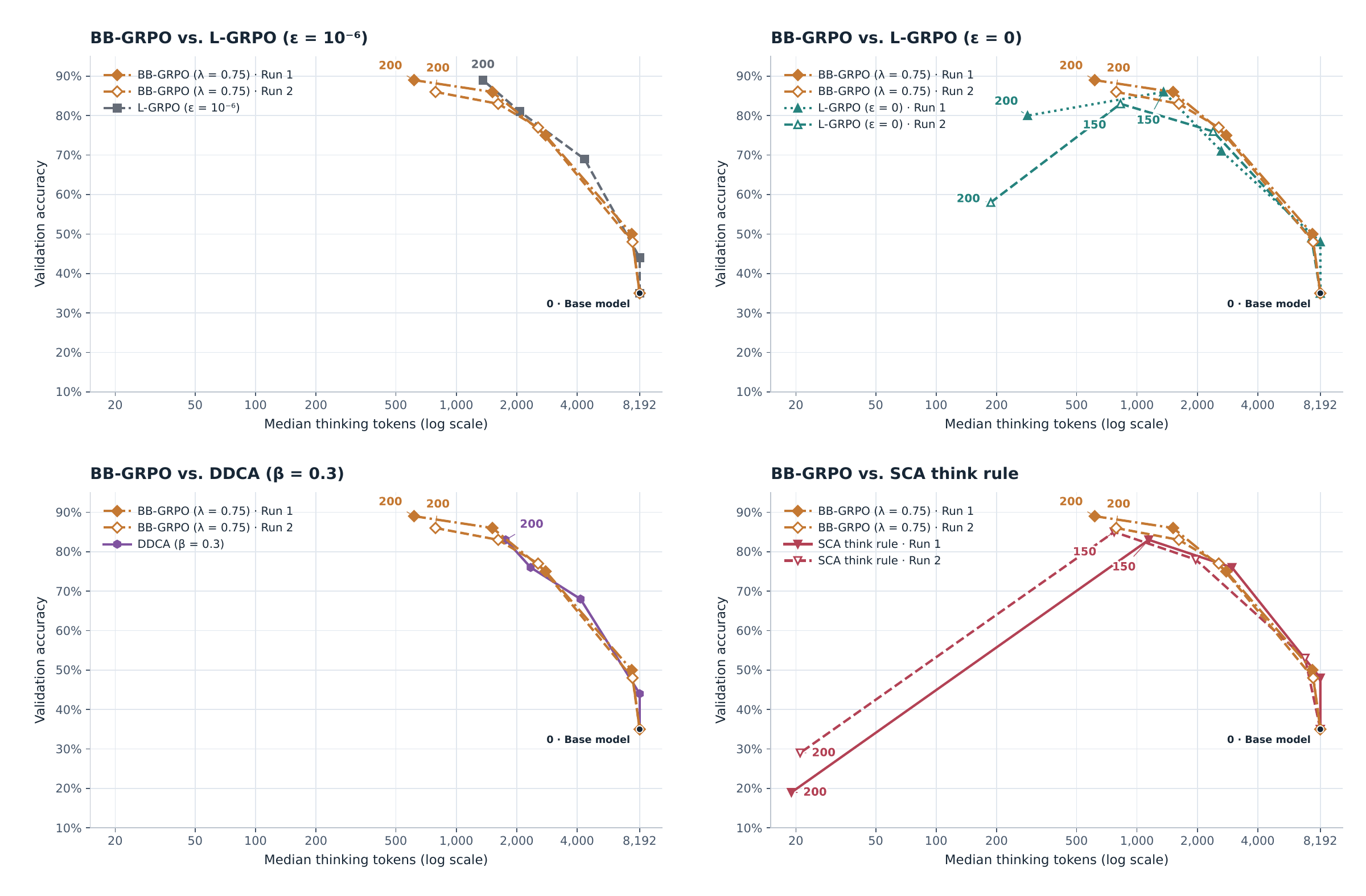}
  \caption{Accuracy against median reasoning length on the level 4--5 validation
  set ($n = 96$), 8{,}192-token cap. Each panel compares BB-GRPO
  ($\lambda = 0.75$, two runs) with one baseline rule. Markers are checkpoints at
  episodes 0, 50, 100, 150 and 200; numbers mark the episode.}
  \label{fig:tradeoff}
\end{figure}

Figure~\ref{fig:tradeoff} shows the validation checkpoints. BB-GRPO with
$\lambda = 0.75$ reaches 86--89\% accuracy at 616--788 tokens, and its accuracy
does not fall between episodes 150 and 200 in either run. L-GRPO with
$\varepsilon = 0$ and the SCA think rule compress as fast or faster up to
episode 150, but collapse by episode 200 in all four runs: accuracy drops to
58--80\% and 19--29\%, respectively. DDCA and L-GRPO with
$\varepsilon = 10^{-6}$ remain stable and compress less, to 1{,}762 and
1{,}357 tokens.

Table~\ref{tab:math500} reports the evaluation on the full MATH-500 set. For
BB-GRPO and DDCA we evaluate the final checkpoint; for the two rules that
collapse, the checkpoint at episode 150, their best on the validation set. Both
BB-GRPO runs are more accurate than every baseline checkpoint. BB-GRPO is
2.6--4.2 points more accurate than DDCA with 2.7--2.8$\times$ shorter reasoning,
and it matches or exceeds the best checkpoints of L-GRPO (1.4--3.0 points,
1.07--1.12$\times$ shorter) and of the SCA think rule (1.6--4.0 points,
1.0--1.7$\times$ shorter).

Two further observations relate to SCA. First, SCA reports that compressing
reasoning alone changes the final answer and adds an answer-alignment objective
to control it. In our setting, restricting both the bonus and the loss to
reasoning tokens was sufficient. The model does not move its reasoning into the
answer: the median answer length does not grow but falls from 482 to 285--337
tokens. The answer also does not collapse and remains about 300 tokens long,
while accuracy rises from 50.0\% to 91.6--93.2\%. Second, SCA reports that LoRA trained on GSM8K yields little compression and trains all parameters. In our setting LoRA with rank 16 is sufficient to reduce the median reasoning length from 7{,}475 to
508--534 tokens. Appendix~\ref{app:examples} shows the output of the base model and of BB-GRPO on the same question.

\begin{table}[!htbp]
\centering
\begin{tabular}{lcccccc}
\toprule
Checkpoint & Acc. & L4--5 & Median & Mean & Q95 & Answer \\
\midrule
BB-GRPO, $\lambda = 0.75$, run 1, ep.\ 200 & \textbf{93.2} & \textbf{88.9} & 508 & 1{,}096 & 4{,}809 & 285 \\
BB-GRPO, $\lambda = 0.75$, run 2, ep.\ 200 & 91.6 & 85.5 & 534     & 1{,}162 & 4{,}591 & 337 \\
\midrule
L-GRPO, $\varepsilon = 0$, ep.\ 150        & 90.2 & 84.7 & 570     & 1{,}313 & 6{,}725 & 327 \\
SCA think rule, run 2, ep.\ 150            & 90.0 & 82.8 & 888     & 1{,}798 & 8{,}192 & 381 \\
SCA think rule, run 1, ep.\ 150            & 89.2 & 82.1 & 528     & 1{,}180 & 5{,}838 & 271 \\
DDCA, $\beta = 0.3$, ep.\ 200              & 89.0 & 81.6 & 1{,}434 & 2{,}449 & 8{,}192 & 457 \\
L-GRPO, $\varepsilon = 0$, ep.\ 200        & 70.8 & 58.0 & 112     & 421     & 1{,}539 & 108 \\
\midrule
Base model                                 & 50.0 & 32.8 & 7{,}475 & 5{,}847 & 8{,}192 & 482 \\
\bottomrule
\end{tabular}
\caption{Evaluation on the full MATH-500 set ($n = 500$), one sample per
question, 8{,}192-token budget. Acc.\ and L4--5: accuracy (\%) on all questions
and on levels 4--5. Median, Mean, Q95: reasoning length in tokens. Answer: median
length of the final answer.}
\label{tab:math500}
\end{table}

\FloatBarrier

\section{Limitations and Conclusion}
\label{sec:limitations}

\paragraph{Limitations.} BB-GRPO is intended for thinking models with a stable
boundary between reasoning and answer. Our experiments cover one model,
Qwen3.5-4B with LoRA, on mathematical problems, with a budget of 200--400
training episodes and one or two runs per configuration. The baselines are
compared as advantage rules inside our protocol rather than as the full
pipelines of the original papers; in particular, SCA is used without answer
alignment. Compression strength has to match the task: on the easier algebra
subset with $\lambda = 0.25$, one of two runs at the 8{,}192-token cap
over-compressed by episode 200, and the run at the 2{,}048-token cap lost
accuracy at episode 400. On the level 4--5 set with $\lambda = 0.75$, a run continued beyond the 200-episode budget stopped reasoning after episode 275 (Appendix~\ref{app:stopping}). The effect of $\lambda$ on the final length
was not monotonic in our runs. Raising $\lambda$ from 0.25 to 0.75 strengthened compression, but raising it further to 1.0 did not (Appendix~\ref{app:lambda}, Figure~\ref{fig:lambda}).

\paragraph{Conclusion.} We introduced BB-GRPO, a single additive term in the
GRPO advantage that rewards correct responses for being shorter than the longest
correct response in their group and never penalizes a correct response for its
length. The bonus and the loss are computed on reasoning tokens only. On
MATH-500 with Qwen3.5-4B, BB-GRPO shortens the median reasoning trace from
7{,}475 to 508--534 tokens while accuracy under an 8{,}192-token budget rises
from 50.0\% to 91.6--93.2\%. In the same protocol it is more accurate than the
L-GRPO, DDCA, and SCA think rules at a comparable or shorter reasoning length, and it
is the only strongly compressing rule that does not lose accuracy within the
training budget. We hope that BB-GRPO serves as a simple baseline for future
work on efficient reasoning.

\bibliographystyle{plainnat}
\bibliography{references}

\clearpage
\appendix
\section{Appendix}

\subsection{Stopping Criteria}
\label{app:stopping}
Section~\ref{sec:method} argues that the pressure on length grows with the fraction of
all-correct groups, which motivates early stopping. To illustrate this property, we continued the first $\lambda=0.75$ run from episode 200 to episode
400 on 200 new questions. The fraction of all-correct training groups rose from
50\% in episodes 201--250 to 73\% in episodes 251--287. Validation accuracy was
80--83\% up to episode 275, with a median of 466--562 reasoning tokens. After
that the model stopped reasoning: the median length fell to 27 tokens at episode
300 and to 1 at episode 400, and accuracy fell to 52\% and 24\%. In both $\lambda = 0.75$ runs the highest validation accuracy within the 200-episode budget is at episode 200 (89\% and 86\%), the checkpoints used in Section~\ref{sec:exp-rules}, and the continued run does not exceed it later. Since the drop comes after accuracy has been reached and is visible on the validation set, stopping before it loses no accuracy. For this reason we use a standard early stopping instead of adding a schedule or a controller for $\lambda$.

\subsection{Sensitivity to $\lambda$}
\label{app:lambda}

\begin{figure}[!htbp]
  \centering
  \includegraphics[width=0.75\linewidth]{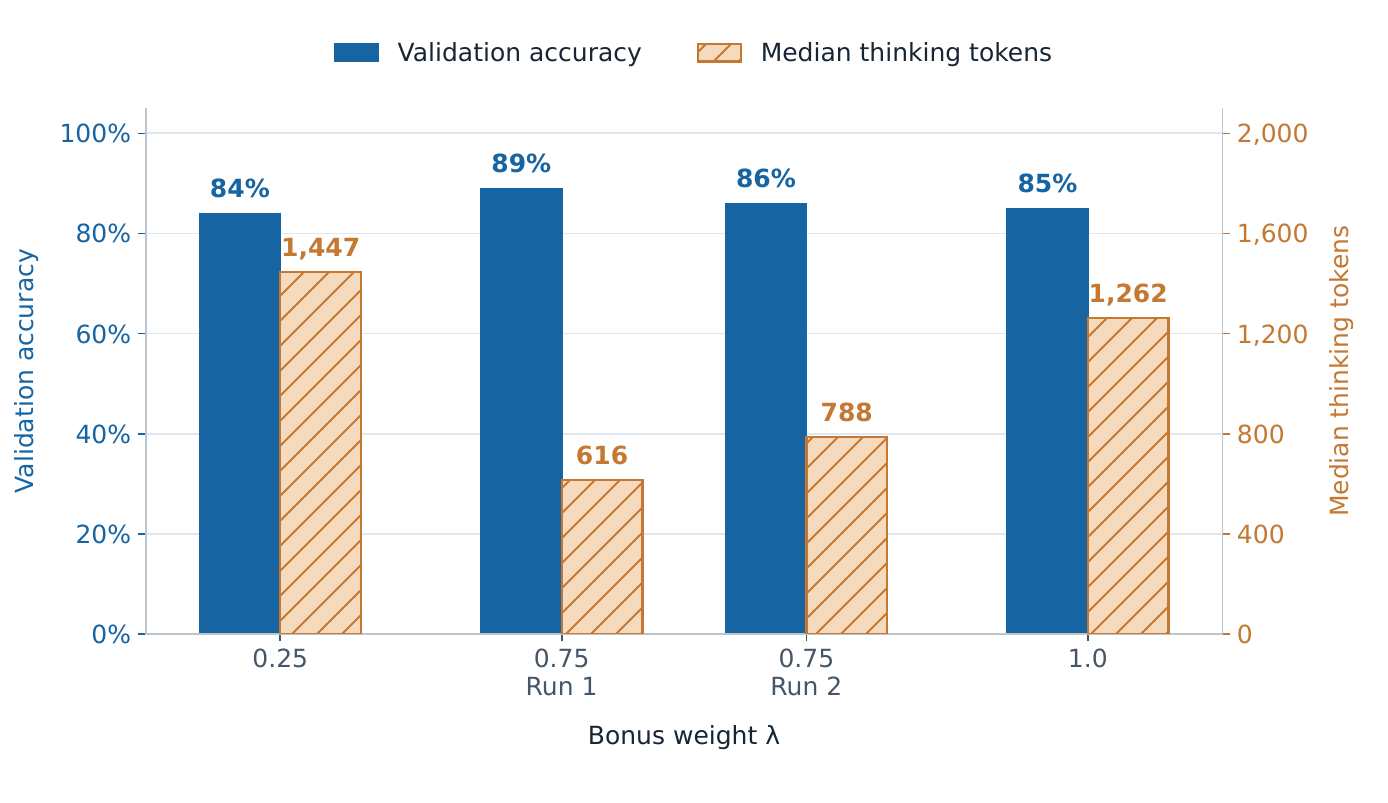}
  \caption{Validation accuracy and median reasoning length of BB-GRPO at episode
  200 for different values of $\lambda$ (level 4--5 validation set, $n = 96$,
  8{,}192-token cap).}
  \label{fig:lambda}
\end{figure}

Figure~\ref{fig:lambda} shows BB-GRPO with three values of the bonus weight
$\lambda$ on the level 4--5 validation set after 200 episodes with an
8{,}192-token cap. Accuracy stays within 84--89\% for all values, and no run
loses accuracy between episodes 150 and 200. The median reasoning length does
not change monotonically with $\lambda$: 1{,}447 tokens at $\lambda = 0.25$,
616 and 788 tokens in the two runs at $\lambda = 0.75$, and 1{,}262 tokens at
$\lambda = 1.0$. The values $\lambda = 0.25$ and $\lambda = 1.0$ have one run
each, and the difference between them is within the variation we observe
between repeated runs.

\subsection{Example Generations}
\label{app:examples}

We show the full output of the base model and of BB-GRPO ($\lambda = 0.75$,
run 1, episode 200) for one level-3 question from MATH-500. Both outputs are
sampled with the evaluation settings and the same seed, and both are correct.

\begin{modeloutput}{Base model}
<|im_start|>system
Please reason step by step, and put your final answer within \boxed{}.<|im_end|>
<|im_start|>user
Mr. Brennan has 7 boys and 4 girls in his statistics class. In how many ways can he pick 3 boys and 2 girls to give a group presentation tomorrow? (The order in which the boys and girls are chosen does not matter.)<|im_end|>
<|im_start|>assistant
<think>
Here's my thought process for solving this combinatorics problem:

1.  **Analyze the Request:**
    *   **Given:** A class with 7 boys and 4 girls.
    *   **Goal:** Select 3 boys and 2 girls for a presentation.
    *   **Constraint:** The order of selection does not matter.
    *   **Output:** The number of ways to make this selection.

2.  **Identify the Mathematical Concept:**
    *   Since order *doesn't* matter, this is a combination problem. If order mattered, I would need to use permutations.
    *   The formula for combinations is $C(n, k)$ or $\binom{n}{k}$, which represents choosing $k$ items from a set of $n$ distinct items.
    *   Formula: $\binom{n}{k} = \frac{n!}{k!(n-k)!}$.

3.  **Break Down the Problem:**
    *   **Step 1: Choosing the Boys.**
        *   Total number of boys ($n_b$) = 7.
        *   Number of boys to choose ($k_b$) = 3.
        *   Number of ways to choose boys = $\binom{7}{3}$.
    *   **Step 2: Choosing the Girls.**
        *   Total number of girls ($n_g$) = 4.
        *   Number of girls to choose ($k_g$) = 2.
        *   Number of ways to choose girls = $\binom{4}{2}$.
    *   **Step 3: Combining the Results.**
        *   Since the choice of boys and the choice of girls are independent events that happen together to form the group, I need to multiply the number of ways for each part (Fundamental Counting Principle).
        *   Total ways = (Ways to choose boys) $\times$ (Ways to choose girls).

4.  **Perform the Calculations:**

    *   **Calculation for Boys ($\binom{7}{3}$):**
        *   $\binom{7}{3} = \frac{7!}{3!(7-3)!} = \frac{7!}{3!4!}$
        *   $7! = 7 \times 6 \times 5 \times 4 \times 3 \times 2 \times 1$
        *   $3! = 3 \times 2 \times 1 = 6$
        *   $4! = 4 \times 3 \times 2 \times 1 = 24$
        *   $\frac{7 \times 6 \times 5 \times 24}{6 \times 24}$
        *   Cancel out $6$ from numerator and denominator. Cancel out $4!$ (which is 24).
        *   Wait, simpler way:
            $\frac{7 \times 6 \times 5}{3 \times 2 \times 1}$
        *   $3 \times 2 \times 1 = 6$.
        *   So, $\frac{7 \times 6 \times 5}{6} = 7 \times 5$.
        *   $7 \times 5 = 35$.

    *   **Calculation for Girls ($\binom{4}{2}$):**
        *   $\binom{4}{2} = \frac{4!}{2!(4-2)!} = \frac{4!}{2!2!}$
        *   $4! = 24$
        *   $2! = 2$
        *   $\frac{24}{2 \times 2} = \frac{24}{4} = 6$.
        *   Alternative calculation: $\frac{4 \times 3}{2 \times 1} = \frac{12}{2} = 6$.

    *   **Calculation for Total:**
        *   Total ways = $35 \times 6$.
        *   $35 \times 2 = 70$.
        *   $70 \times 3 = 210$.
        *   Or: $30 \times 6 = 180$, $5 \times 6 = 30$, $180 + 30 = 210$.

5.  **Review and Verify:**
    *   Problem asks for "in how many ways".
    *   Boys: 7, need 3. $\binom{7}{3} = \frac{7 \times 6 \times 5}{3 \times 2 \times 1} = 35$. Correct.
    *   Girls: 4, need 2. $\binom{4}{2} = \frac{4 \times 3}{2 \times 1} = 6$. Correct.
    *   Multiplication: $35 \times 6 = 210$. Correct.
    *   Does the order matter? No, prompt explicitly states it does not. So combinations are the right approach.

6.  **Construct the Final Output:**
    *   State the formula used.
    *   Show the calculation for the boys.
    *   Show the calculation for the girls.
    *   Multiply the results.
    *   State the final answer clearly within the requested format.

    *Drafting the response:*
    To solve this problem, we need to find the number of combinations for selecting the boys and the number of combinations for selecting the girls, and then multiply them together because these are independent choices.

    1.  **Choosing the Boys:**
        We need to choose 3 boys out of 7. The formula for combinations is $C(n, k) = \frac{n!}{k!(n-k)!}$.
        $C(7, 3) = \frac{7!}{3!(7-3)!} = \frac{7 \times 6 \times 5}{3 \times 2 \times 1} = 35$.

    2.  **Choosing the Girls:**
        We need to choose 2 girls out of 4.
        $C(4, 2) = \frac{4!}{2!(4-2)!} = \frac{4 \times 3}{2 \times 1} = 6$.

    3.  **Total Ways:**
        Multiply the number of ways to choose the boys by the number of ways to choose the girls.
        $35 \times 6 = 210$.

    The answer is 210.

7.  **Final Polish:** Ensure the formatting is clean and follows the "boxed" instruction.
    The prompt asks to put the answer within \boxed{}.
    Final Answer: 210.

    Let me double check the prompt constraints again. "The order in which the boys and girls are chosen does not matter." -> Combinations.
    "Mr. Brennan has 7 boys and 4 girls." -> n_b=7, n_g=4.
    "pick 3 boys and 2 girls." -> k_b=3, k_g=2.
    Everything aligns.

    Calculation check again:
    $\binom{7}{3} = 35$.
    $\binom{4}{2} = 6$.
    $35 \times 6 = 210$.
    Looks solid.

    Wait, is there any ambiguity about "group presentation"? Could it imply distinct positions? No, usually "give a group presentation" implies a set of people working together. "The order... does not matter" confirms this is a set selection problem. If order mattered, it would be a permutation problem or "positions in a lineup". The text is clear.

    Let's write out the steps clearly.
    Step 1: Calculate ways to choose boys.
    Step 2: Calculate ways to choose girls.
    Step 3: Multiply results.

    Ready to generate output.
    \boxed{210}.
    Wait, the user prompt says "If the question has a final answer, please place the answer in \boxed{}."
    So the last sentence should be "The number of ways is \boxed{210}." or just the boxed number. Usually providing the reasoning first is better.

    Final check:
    7 boys choose 3:
    (7C3) = (7*6*5)/(3*2*1) = 35.
    4 girls choose 2:
    (4C2) = (4*3)/(2*1) = 6.
    35 * 6 = 210.
    Looks perfect.

    One tiny check, sometimes people mix up C(n,k) = C(n,n-k).
    C(7,4) = 7*6*5*4 / 24 = 35.
    C(4,2) = 6.
    Same result, just different thinking. The direct calculation is safer to write down.

    Structure of the response:
    - Explanation of using Combinations.
    - Calculation for Boys.
    - Calculation for Girls.
    - Multiplication.
    - Boxed final answer.
    This seems complete and correct.

    Let's quickly check if there is any interpretation where the class size matters differently? "Mr. Brennan has 7 boys and 4 girls". Total students = 11. We are selecting 5 people. But we have constraints on gender.
    If we were just selecting 5 people from 11, it would be C(11,5).
    But we have specific gender requirements. So we treat it as selecting from disjoint sets (boys and girls) with specific quotas. This is equivalent to selecting a multiset from two categories, or just product of two combinations. The logic holds.

    Let's verify the multiplication one more time mentally.
    35 * 6
    30 * 6 = 180
    5 * 6 = 30
    180 + 30 = 210.
    Correct.

    Okay, writing the response.
    1. Identify that we need to use combinations since order doesn't matter.
    2. Formula: $C(n, k) = \frac{n!}{k!(n-k)!}$.
    3. Calculate $C(7, 3)$ for the boys.
    4. Calculate $C(4, 2)$ for the girls.
    5. Multiply the results.
    6. Box the result.

    The question asks "In how many ways...".
    Answer is 210.

    Double check: Did I miss-read "7 boys and 4 girls"? No.
    Did I miss-read "pick 3 boys and 2 girls"? No.
    Did I miss-read "order does not matter"? No.

    Looks good.

    Wait, is there any ambiguity on "pick ... to give a group presentation"?
    Does it imply that Mr. Brennan picks *which* boys/girls, or just picks *from* them?
    "In how many ways can he pick" implies the selection process.
    Yes, standard combinatorics phrasing.

    No tricky business detected.

    Final Answer construction:
    To find the number of ways Mr. Brennan can pick the students, we calculate the number of combinations for selecting the boys and the number of combinations for selecting the girls, and then multiply these values together.

    1.  **Selecting the Boys:**
        There are 7 boys, and we need to choose 3. The number of ways to do this is given by the combination formula $\binom{n}{k}$:
        $$ \binom{7}{3} = \frac{7!}{3!(7-3)!} = \frac{7!}{3!4!} = \frac{7 \times 6 \times 5}{3 \times 2 \times 1} = 35 $$

    2.  **Selecting the Girls:**
        There are 4 girls, and we need to choose 2. The number of ways to do this is:
        $$ \binom{4}{2} = \frac{4!}{2!(4-2)!} = \frac{4!}{2!2!} = \frac{4 \times 3}{2 \times 1} = 6 $$

    3.  **Total Ways:**
        Since the choice of boys and girls are independent, we multiply the number of ways for each group:
        $$ 35 \times 6 = 210 $$

    There are 210 ways.
    The box should contain just the number or the statement. I will put just the number or the number with text. Usually just the number is safest for automated parsers, but here it's human readable. I will put \boxed{210}.

    Wait, I should ensure the format is standard LaTeX inside the box.
    \boxed{210} is correct.

    Let's re-read the prompt one last time. "If the question has a final answer, please place the answer in \boxed{}."
    Okay.
    The reasoning is sound.
    Boys: $\binom{7}{3} = 35$.
    Girls: $\binom{4}{2} = 6$.
    Total: 210.

    No other constraints.
    "The order in which the boys and girls are chosen does not matter." - handled.
    "tomorrow" - irrelevant context.
    "statistics class" - irrelevant context.
    "Mr. Brennan" - irrelevant context.

    The solution is robust.
    Ready.
</think>

To find the number of ways Mr. Brennan can select the group, we need to calculate the number of combinations for selecting the boys and the number of combinations for selecting the girls. Since the order in which they are chosen does not matter, we use the combination formula:

$$ C(n, k) = \binom{n}{k} = \frac{n!}{k!(n-k)!} $$

**Step 1: Choose 3 boys from 7**
We need to select 3 boys out of the available 7.
$$ C(7, 3) = \frac{7!}{3!(7-3)!} = \frac{7!}{3!4!} $$
$$ C(7, 3) = \frac{7 \times 6 \times 5}{3 \times 2 \times 1} $$
$$ C(7, 3) = \frac{210}{6} = 35 $$

**Step 2: Choose 2 girls from 4**
We need to select 2 girls out of the available 4.
$$ C(4, 2) = \frac{4!}{2!(4-2)!} = \frac{4!}{2!2!} $$
$$ C(4, 2) = \frac{4 \times 3}{2 \times 1} $$
$$ C(4, 2) = \frac{12}{2} = 6 $$

**Step 3: Calculate the total number of ways**
To find the total number of ways to form the group, we multiply the number of ways to choose the boys by the number of ways to choose the girls (Fundamental Counting Principle).

$$ \text{Total Ways} = (\text{Ways to choose boys}) \times (\text{Ways to choose girls}) $$
$$ \text{Total Ways} = 35 \times 6 $$
$$ \text{Total Ways} = 210 $$

\boxed{210}<|im_end|>
<|endoftext|>
\end{modeloutput}

\begin{modeloutput}{BB-GRPO ($\lambda = 0.75$)}
<|im_start|>system
Please reason step by step, and put your final answer within \boxed{}.<|im_end|>
<|im_start|>user
Mr. Brennan has 7 boys and 4 girls in his statistics class. In how many ways can he pick 3 boys and 2 girls to give a group presentation tomorrow? (The order in which the boys and girls are chosen does not matter.)<|im_end|>
<|im_start|>assistant
<think>
The user wants me to calculate the number of ways to choose 3 boys and 2 girls from a class of 7 boys and 4 girls.

1.  **Identify the total number of boys:** 7.
2.  **Identify the total number of girls:** 4.
3.  **Identify the number of boys to choose:** 3.
4.  **Identify the number of girls to choose:** 2.
5.  **Calculate the number of ways to choose the boys:** This is a combination problem since order doesn't matter. The formula for combinations is $\binom{n}{k}$. So, $\binom{7}{3}$.
    $$ \binom{7}{3} = \frac{7!}{3!(7-3)!} = \frac{7!}{3!4!} = \frac{7 \times 6 \times 5}{3 \times 2 \times 1} = 35 $$
6.  **Calculate the number of ways to choose the girls:** Similarly, $\binom{4}{2}$.
    $$ \binom{4}{2} = \frac{4!}{2!(4-2)!} = \frac{4!}{2!2!} = \frac{4 \times 3}{2 \times 1} = 6 $$
7.  **Calculate the total number of ways:** Multiply the number of ways to choose the boys by the number of ways to choose the girls.
    $$ 35 \times 6 = 210 $$

The total number of ways is 210.
</think>

To find the number of ways to pick 3 boys and 2 girls, we calculate the number of combinations for each group separately and then multiply them.

1.  **Choose 3 boys from 7:**
    The number of ways to choose 3 boys from 7 is given by the combination formula $\binom{n}{k} = \frac{n!}{k!(n-k)!}$.
    $$ \binom{7}{3} = \frac{7!}{3!(7-3)!} = \frac{7!}{3!4!} = \frac{7 \times 6 \times 5}{3 \times 2 \times 1} = 35 $$

2.  **Choose 2 girls from 4:**
    The number of ways to choose 2 girls from 4 is:
    $$ \binom{4}{2} = \frac{4!}{2!(4-2)!} = \frac{4!}{2!2!} = \frac{4 \times 3}{2 \times 1} = 6 $$

3.  **Total number of ways:**
    Multiply the number of ways to choose the boys by the number of ways to choose the girls.
    $$ 35 \times 6 = 210 $$

\boxed{210}<|im_end|>
<|endoftext|>
\end{modeloutput}

\end{document}